\pdfoutput=1
\documentclass[letterpaper]{article}
\usepackage{aaai2027}
\usepackage[hyphens]{url}
\usepackage{graphicx}
\usepackage{natbib}
\usepackage{caption}
\usepackage{algorithm}
\usepackage{algorithmic}
\usepackage{newfloat}
\usepackage{listings}
\usepackage{booktabs}
\usepackage{amsmath}
\usepackage{amssymb}
\usepackage{multirow}

\DeclareCaptionStyle{ruled}{labelfont=normalfont,labelsep=colon,strut=off}
\floatstyle{ruled}
\newfloat{listing}{tb}{lst}{}
\floatname{listing}{Listing}

\title{Dual-Coordinate Temporal Evidence Calibration for Multivariate Time-Series Anomaly Detection}

\author{
    Keyu Shen\textsuperscript{\rm 1},
    Ying Fu\textsuperscript{\rm 1}\corresponding,
    Ziliang Wang\textsuperscript{\rm 2},
    Junbo Zhang\textsuperscript{\rm 1, 3, 4, 5},
    Tianrui Li\textsuperscript{\rm 1}
}
\affiliations{
    \textsuperscript{\rm 1}School of Computing and Artificial Intelligence, Southwest Jiaotong University, Chengdu, China\\
    \textsuperscript{\rm 2}School of Artificial Intelligence, Central South University\\
    \textsuperscript{\rm 3}JD Intelligent Cities Research, China\\
    \textsuperscript{\rm 4}JD iCity, JD Technology, China\\
    \textsuperscript{\rm 5}Beijing Key Laboratory of Traffic Data Mining and Embodied Intelligence\\
    YingFu@swjtu.edu.cn
}

\copyrighttext{Extended author manuscript of the paper accepted at AAAI-27.}

\begin{document}

\maketitle

\begin{abstract}
Forecasting-based methods for multivariate time-series anomaly detection commonly use prediction errors as anomaly evidence, relying on anomalous segments to produce large prediction errors. However, when the overall adjacent variation of a time series is weak or some local segments exhibit weak adjacent variation, the model may still produce small prediction errors even when these segments are anomalous, causing them to be misclassified as normal.
To address these limitations, we propose DTEC, a Dual-Coordinate Temporal Evidence Calibration framework. 
To account for variations in the effectiveness of prediction errors as anomaly evidence under different levels of overall adjacent variation, DTEC maps prediction error deviations from the training error distribution to a predictive coordinate and calibrates it according to the overall adjacent variation, reducing the influence of prediction error evidence when this variation is weak.
Beyond calibrating prediction error evidence using the overall adjacent variation of the training data, DTEC further compares local adjacent variation with the corresponding training distributions at multiple temporal scales, maps the extent of its downward deviation to a motion coordinate, and combines this coordinate with the predictive coordinate to form a dual-coordinate representation.
Based on this dual-coordinate representation, DTEC models each window as an empirical distribution of patch-level dual-coordinate points to preserve within-window heterogeneity of localized deviations and the joint pattern of the two evidence types, and uses the transport cost from this distribution to a Wasserstein barycenter learned from the training windows as the anomaly score.
Extensive experiments on TSB-AD-M show that DTEC achieves the best overall performance, improving VUS-PR by \(18.6\%\) over the strongest baseline while remaining lightweight.
\end{abstract}

\begin{links}
    \link{Code}{https://github.com/yukee0321/DTEC}
\end{links}

\section{Introduction}\label{sec:intro}

Multivariate time-series anomaly detection (MTSAD) supports the monitoring of industrial systems, cloud services, medical devices, and cyber-physical infrastructure \citep{blazquez2021review,jacob2021exathlon}. Because anomalies are rare and difficult to label, unsupervised detectors commonly learn normal temporal behavior from unlabeled training data assumed to be predominantly normal and assign anomaly scores to subsequent observations \citep{su2019omnianomaly,dai2022ganf}. Forecasting-based detectors implement this principle by predicting future values from historical observations and using prediction errors as anomaly evidence \citep{zhao2020mtadgat,deng2021gdn}.

\begin{figure}[t]
    \centering
    \includegraphics[width=\columnwidth]{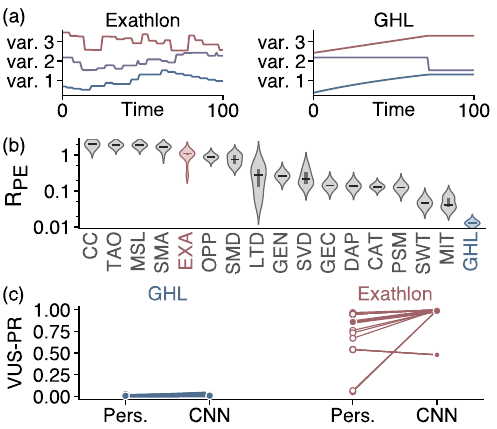}
    \caption{
    (a) Standardized segments from Exathlon and GHL.
    (b) Median and interquartile range of the excitation ratio \(R_{\mathrm{PE}}\) computed from the training prefixes of the 17 dataset families, shown on a logarithmic scale; GHL and Exathlon are highlighted.
    (c) VUS-PR of the prediction errors from the persistence predictor and the causal CNN predictor on the 23 GHL and 25 Exathlon subsets. Each point denotes one subset, and each line connects the two VUS-PR values for the same subset.
    }
    \label{fig:introduction}
\end{figure}

Forecasting-based detection remains a prevalent paradigm for unsupervised multivariate time-series anomaly detection.
To improve anomaly detection, existing forecasting-based methods mainly strengthen the predictor's use of temporal context and inter-variable dependencies, aiming to reduce prediction errors on normal segments and make anomalous segments more distinguishable through prediction errors.
MTAD-GAT and GDN incorporate historical context and related-variable information into future-value prediction through temporal and feature-oriented attention and learned variable-relation graphs, respectively \citep{zhao2020mtadgat, deng2021gdn}.
GTA and CGAD further enhance the predictor's use of complex temporal and inter-variable dependencies through graph structure learning, Transformer-based temporal modeling, and causal relationship modeling
\citep{ chen2022gta, febrinanto2025cgad}.
Despite advances in predictor design, these methods still commonly construct anomaly scores primarily from prediction errors.

Using prediction errors as anomaly evidence generally assumes that anomalous segments produce large prediction errors. However, when the overall adjacent variation of the training data is weak, adjacent-value persistence alone may allow the predictor to achieve small prediction errors, making prediction errors less effective as anomaly evidence. Figure~\ref{fig:introduction}(a) shows that GHL contains long regions with weak adjacent variation, whereas Exathlon exhibits richer adjacent variation. To quantify the overall adjacent variation of the training data, we define a train-only excitation ratio \(R_{\mathrm{PE}}\), where a smaller value indicates weaker overall adjacent variation; Figure~\ref{fig:introduction}(b) shows that GHL has smaller \(R_{\mathrm{PE}}\) values, whereas Exathlon has larger values. We further introduce a persistence predictor that directly copies the preceding value as a diagnostic baseline. Figure~\ref{fig:introduction}(c) shows that CNN prediction errors and persistence prediction errors yield similar VUS-PR on GHL with small \(R_{\mathrm{PE}}\), whereas CNN prediction errors achieve substantially higher VUS-PR on Exathlon with larger \(R_{\mathrm{PE}}\). These results suggest that CNN prediction errors may become less effective as anomaly evidence when the overall adjacent variation of the training data is weak. Moreover, when some anomalous segments also exhibit weak local adjacent variation, their interior points may still be predicted from preceding observations within the same segment, allowing the model to produce small prediction errors at these anomalous positions and consequently misclassify them as normal.

To address these limitations, we propose DTEC, a Dual-Coordinate Temporal Evidence Calibration framework for unsupervised multivariate time-series anomaly detection. 
First, to account for the potentially reduced effectiveness of prediction errors as anomaly evidence when the training data exhibit weak overall adjacent variation, DTEC maps prediction error deviations from the training error distribution to a time-point-level predictive coordinate and scales its patch-level aggregation by a bounded transformation of the train-only excitation ratio \(R_{\mathrm{PE}}\), thereby reducing the contribution of prediction error evidence to anomaly detection under weak overall adjacent variation.
Second, to identify anomalous segments with unusually weak local adjacent variation for which the model still produces small prediction errors, DTEC constructs a complementary motion coordinate by computing local adjacent variation at multiple temporal scales, comparing it with the corresponding training distribution at each scale, and mapping the extent of its downward deviation to the motion coordinate. Finally, to preserve localized deviations and the joint pattern of the two types of evidence, DTEC represents each window as an empirical distribution of patch-level dual-coordinate points and uses the transport cost from this distribution to a Wasserstein barycenter learned from the training windows as the anomaly score.

Our contributions are summarized as follows:

\begin{itemize}
    \item 
    We propose an adjacent-variation-aware temporal anomaly detection mechanism that uses adjacent-variation information to calibrate and supplement anomaly detection evidence, avoiding the use of prediction error magnitude as the sole evidence for anomaly decisions and thereby improving the model's ability to identify anomalous segments.

    \item 
    We propose a dual-coordinate method for modeling adjacent variation: the predictive coordinate uses the overall adjacent variation of the training data to calibrate prediction error evidence, while the motion coordinate characterizes downward deviations of local adjacent variation from the corresponding training distributions, thereby calibrating and supplementing prediction error evidence at the overall and local levels, respectively.
        
    \item 
    On TSB-AD-M, DTEC achieves state-of-the-art performance, improving VUS-PR by 18.6\% over the strongest baseline while maintaining low runtime and parameter count. 
\end{itemize}

\section{Related Work}
\subsection{Multivariate Time-Series Anomaly Detection}

MTSAD methods learn normal patterns from multivariate sequences and derive anomaly scores from deviations in prediction, reconstruction, or learned representations. Reconstruction and generative approaches encode the temporal patterns of normal data and reconstruct the observed sequence, identifying anomalies through discrepancies between the reconstructed and observed values \citep{su2019omnianomaly,audibert2020usad,challu2022dghl,tuli2022tranad}. Forecasting and dependency-aware methods improve the modeling of expected temporal evolution and inter-variable relationships through temporal predictors, graph structures, or attention mechanisms, and derive anomaly scores from prediction disagreement or dependency inconsistency \citep{zhao2020mtadgat,deng2021gdn,dai2022ganf,xu2022anomalytransformer,dai2024sarad}. Recent work further addresses broader training challenges, including context sensitivity, model overgeneralization, and contamination of the training data, to prevent models from incorrectly generalizing to anomalous patterns \citep{carmona2022ncad,xu2024couta,yue2024subadjacent,tang2024pcrta}. Other studies extend MTSAD to cross-domain transfer and test-time adaptation, enabling detectors to accommodate domain shifts and evolving test distributions \citep{shentu2025dada,kim2026candi,ozer2026streamvae,sun2026sda2d}.

These studies improve normal-pattern learning, robustness to contaminated training data, and adaptation to distribution shifts. However, prior MTSAD work has less often examined how overall adjacent variation affects the effectiveness of prediction errors as anomaly evidence or used unusually weak local adjacent variation as complementary evidence. DTEC complements these directions by using overall adjacent variation for calibration and local adjacent variation for supplementation.

\subsection{Local Temporal Representation}

Beyond the source of anomaly evidence, MTSAD methods also differ in how they preserve temporal structure within a sequence. Many approaches therefore model local patterns across multiple resolutions rather than relying solely on timestamp-wise evidence. 
RAMED employs multi-resolution decoding, TFAD combines time- and frequency-domain information, and DCdetector learns contrastive representations through dual attention \citep{shen2021ramed,zhang2022tfad,yang2023dcdetector}. 
More recent approaches use patches as explicit representation units. 
CATCH partitions the frequency spectrum and models patch-wise channel dependencies, CrossAD captures patterns across temporal scales and windows, and H-PAD learns prototypes associated with different temporal sizes and periodicities \citep{wu2025catch,li2025crossad,shen2025hpad}. 
PaAno embeds short temporal patches and compares them with representative training patches for lightweight anomaly scoring \citep{park2026paano}. Patch-level representations preserve local structure, but prior MTSAD studies have less commonly combined prediction error and local adjacent-variation evidence in a unified representation. DTEC forms dual-coordinate patch points from both and learns a compact normal reference from their distributions.

\subsection{Distributional Reference Learning}

Reference-based methods summarize recurring training behavior through memories, prototypes, or representative distributions. 
MEMTO uses a memory-guided transformer to retain recurring patterns and restrict overly general reconstruction, while PUAD learns representative prototypes through prototype-oriented optimal transport \citep{song2023memto,li2023puad}. 
Such references reduce the need to compare each query directly with the complete training collection and provide structured objects against which deviations can be evaluated.

At the distribution level, optimal transport provides a natural way to compare empirical distributions by softly matching their support points under a transport cost. 
Entropic regularization makes this comparison computationally efficient, while Wasserstein barycenters summarize multiple training distributions with a single representative distribution \citep{cuturi2013sinkhorn,cuturi2014barycenters}. 
In anomaly detection, optimal transport has been used to refine representative prototypes, and barycentric aggregation has been explored for combining matrix-profile evidence \citep{li2023puad,cheema2023matrix}. 
These methods generally construct compact references within a fixed representation space. Prior MTSAD studies have less commonly considered calibrating and supplementing anomaly evidence before learning such a reference.

\begin{figure*}[t]
\centering
\includegraphics[width=\textwidth]{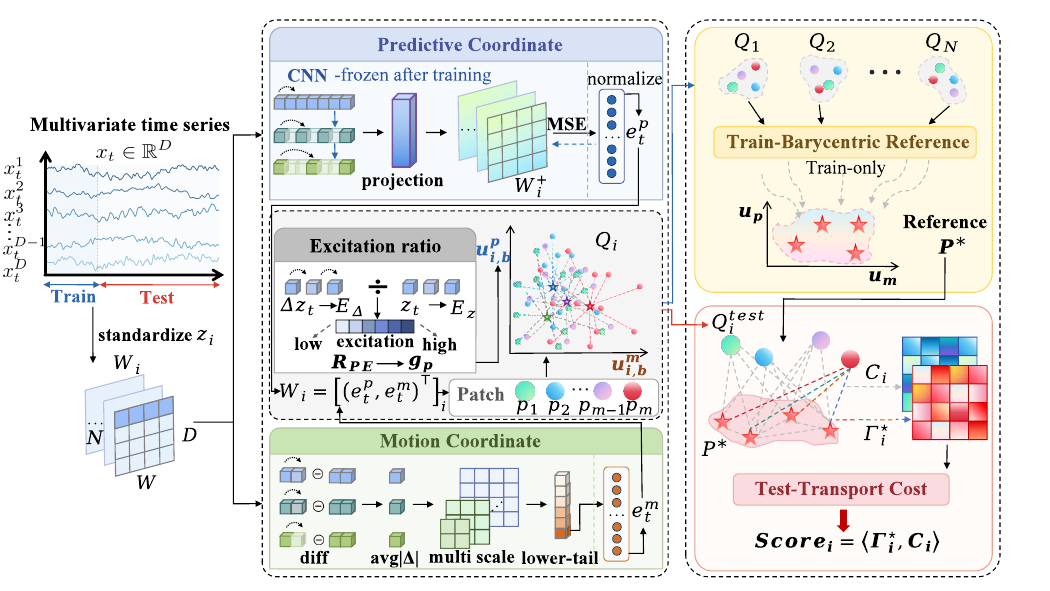}
\caption{
Overview of DTEC.
DTEC constructs predictive and motion coordinates from causal prediction errors and local adjacent variation, respectively, and scales the predictive coordinate using the excitation ratio \(R_{\mathrm{PE}}\).
Each window is represented as an empirical distribution of patch-level dual-coordinate points and scored against a Wasserstein-barycentric normal reference.
}
\label{fig:method-overview}
\end{figure*}

\section{Method}

We consider unsupervised multivariate time-series anomaly detection. Given an unlabeled training sequence and a test sequence, DTEC assigns a continuous anomaly score to each timestamp in the test sequence. As illustrated in Figure~\ref{fig:method-overview}, DTEC proceeds in three stages: (1) Constructing a predictive coordinate from the prediction errors of a causal CNN predictor and a motion coordinate from local adjacent variation. (2) Dividing each window into consecutive patches, summarizing both coordinates within each patch, and forming an empirical distribution of patch-level dual-coordinate points, with the predictive coordinate scaled by a bounded transformation of the excitation ratio. (3) Learning a Wasserstein barycenter from the training-window distributions as a normal reference and scoring each test-window distribution by its transport cost to this reference.

\subsection{Dual-Coordinate Construction}
Let $X^{\mathrm{tr}} \in \mathbb{R}^{T_{\mathrm{tr}} \times D}$ denote the training data and let $X^{\mathrm{te}} \in \mathbb{R}^{T_{\mathrm{te}} \times D}$ denote the test sequence. The goal is to assign a point-wise anomaly score $s_t$ to each test timestamp. All training-derived statistics are estimated from $X^{\mathrm{tr}}$ and fixed during inference. Each observation is standardized as
\begin{equation}
z_t =
\frac{x_t - \mu^{\mathrm{tr}}}{\sigma^{\mathrm{tr}} + \epsilon_s},
\end{equation}
where $\mu^{\mathrm{tr}}$ and $\sigma^{\mathrm{tr}}$ are the mean and standard deviation estimated from the training data, respectively, and $\epsilon_s$ is a small constant for numerical stability. 

Let $Z^{\mathrm{tr}}$ and $Z^{\mathrm{te}}$ denote the standardized forms of $X^{\mathrm{tr}}$ and $X^{\mathrm{te}}$, respectively. 
Given a window length $L$, we construct an input window and its predictive target as 
\begin{equation}
W_i = Z_{i:i+L-1},
\qquad
W_i^+ = Z_{i+1:i+L},
\label{eq:shifted-windows}
\end{equation}

\paragraph{Predictive Coordinate.}
To construct the predictive coordinate, we train a causal dilated CNN predictor $f_\theta$ on the standardized training sequence for next-step prediction. For each $\ell\in\{1,\ldots,L\}$, the output
$\bigl[f_\theta(W_i)\bigr]_\ell$ uses only
$z_i,\ldots,z_{i+\ell-1}$ to predict $W_i^+[\ell]=z_{i+\ell}$. 
We optimize $f_\theta$ using the mean squared prediction error:
\begin{equation}
\theta^\star =
\arg\min_{\theta}
\frac{1}{|\mathcal I_{\mathrm{tr}}|}
\sum_{i\in\mathcal I_{\mathrm{tr}}}
\frac{1}{L D}
\left\|
f_\theta(W_i^{\mathrm{tr}})
-
W_i^{+,\mathrm{tr}}
\right\|_F^2,
\label{eq:causal-predictor-loss}
\end{equation}

After training, we freeze $f_{\theta^\star}$. 
For each input window $W_i$ from $Z\in\{Z^{\mathrm{tr}},Z^{\mathrm{te}}\}$, the window-level prediction error is
\begin{equation}
r_i(Z)
=
\frac{1}{L D}
\left\|
f_{\theta^\star}(W_i)
-
W_i^+
\right\|_F^2,
\label{eq:window-prediction-residual}
\end{equation}
Each $r_i(Z)$ is assigned to the target timestamps $\{i+1,\ldots,i+L\}$; overlapping assignments are averaged to obtain the timestamp-level prediction error $\bar r_t(Z)$.
Because the causal predictor at each position can only use preceding observations within the window, early positions have less context and may produce larger errors that do not necessarily reflect anomalies. Window-level averaging mitigates this effect. 
The resulting timestamp-indexed predictive signal is subsequently summarized together with the motion coordinate over consecutive patches, allowing the window to be represented by multiple local dual-coordinate points rather than a single global statistic.

We estimate a robust center $m_p$ and scale $a_p$ from the training errors:
\begin{equation}
m_p
=
\operatorname{median}_{t}
\bar r_t(Z^{\mathrm{tr}}),
\end{equation}
\begin{equation}
a_p
=
\operatorname{MAD}_{N}
\left(
\left\{
\bar r_t(Z^{\mathrm{tr}})
\right\}_{t}
\right)
+
\epsilon_m,
\end{equation}
The statistics $m_p$ and $a_p$ are estimated once from the training data and then frozen. The predictive coordinate is
\begin{equation}
e_t^p(Z)
=
\psi
\left(
\left[
\frac{
\bar r_t(Z)-m_p
}{
a_p
}
\right]_+
\right),
\end{equation}
Here, $[\cdot]_+$ retains deviations above the training median. 
We use $\psi(v)=v$ for $v\le c_\psi$ and $\psi(v)=c_\psi+\log(1+v-c_\psi)$ for $v>c_\psi$, with $c_\psi=-\log(10^{-9})$, so only extreme deviations are compressed.

\paragraph{Motion Coordinate.}
Since global scaling cannot increase prediction errors that are already small within weakly varying segments, we construct the motion coordinate directly from the standardized observations. We average the absolute adjacent differences over the $D$ variables:
\begin{equation}
q_t(Z)
=
\frac{1}{D}
\sum_{j=1}^{D}
\left|
z_{t,j}-z_{t-1,j}
\right|,
\end{equation}
The first adjacent difference during training is set to zero, and the first adjacent difference at test time is computed from the last standardized training observation.

Let $\mathcal H$ be a set of logarithmically spaced moving-average scales determined by the training sequence length, and let $A_h(q)_t$ denote the local average of $q$ at scale $h$. These scales capture local adjacent variation over different temporal ranges. At each scale, we evaluate how far the local adjacent variation falls into the lower tail of its training distribution using the empirical lower-tail probability:
\begin{equation}
\widehat F_h^{\mathrm{tr}}(u)
=
\frac{
1+
\sum_{t=1}^{T_{\mathrm{tr}}}
\mathbf 1
\left[
A_h(q^{\mathrm{tr}})_t\le u
\right]
}{
T_{\mathrm{tr}}+1
},
\end{equation}
This probability places different scales on a common rank, with smaller values indicating abnormally low local adjacent variation.

After estimating $\mathcal H$ and $\widehat F_h^{\mathrm{tr}}$ from $Z^{\mathrm{tr}}$, we freeze them and compute the coordinate for $Z\in\{Z^{\mathrm{tr}},Z^{\mathrm{te}}\}$ as
\begin{equation}
e_t^{m}(Z)
=
\max_{h\in\mathcal H}
\left\{
-\log
\left(
\max
\left(
\widehat F_h^{\mathrm{tr}}
\left(A_h(q)_t\right),
\epsilon_p
\right)
\right)
\right\},
\end{equation}
Here, $\epsilon_p>0$ prevents $\log 0$. The motion coordinate retains the strongest lower-tail deviation across scales.

The two coordinates define a timestamp-wise vector
\(\mathbf e_t(Z)=\left[e_t^{p}(Z), e_t^{m}(Z)\right]^\top\)
for later patch construction.

\subsection{Excitation-Conditioned Patch Construction}
\paragraph{Excitation ratio and bounded transformation.}
Let \(Z_-=[z_1,\ldots,z_{T_{\mathrm{tr}}-1}]\) and \(Z_+=[z_2,\ldots,z_{T_{\mathrm{tr}}}]\) denote consecutive pairs of the standardized training sequence. We define their variation as \(\Delta Z=Z_+-Z_-\).
We compute the average squared adjacent difference and the average squared magnitude of the standardized training sequence:
\begin{equation}
E_\Delta
=
\frac{\|\Delta Z\|_F^2}
{D(T_{\mathrm{tr}}-1)},
\qquad
E_z
=
\frac{1}{DT_{\mathrm{tr}}}
\sum_{t=1}^{T_{\mathrm{tr}}}
\|z_t\|_2^2 ,
\end{equation}
and define the excitation ratio as
\begin{equation}
R_{\mathrm{PE}}
=
\frac{E_\Delta}{E_z+\epsilon_E},
\end{equation}
where $\epsilon_E > 0$ is a small stabilizer.
We derive a bound connecting $R_{\mathrm{PE}}$ to the persistence of excitation condition (Technical Supplement~\ref{app:pe-proxy}):
\begin{equation}
\frac{\lambda_{\min}(G_2)}{E_z + \epsilon_E} \le \frac{R_{\mathrm{PE}}}{2},
\label{eq:pe-one-sided-bound}
\end{equation}
where $G_2$ is the normalized Gramian of the order-two Hankel matrix of the training sequence. 
A small \(R_{\mathrm{PE}}\) therefore implies a weak excitation direction in the Hankel Gramian. This bound provides a theoretical interpretation of small \(R_{\mathrm{PE}}\), while the empirical results in the Introduction show that prediction errors can be less effective as anomaly evidence on sequences with small \(R_{\mathrm{PE}}\). Together, these complementary observations motivate using \(R_{\mathrm{PE}}\) as a continuous calibration statistic for the predictive coordinate. Since the bound is one-sided, a large \(R_{\mathrm{PE}}\) does not guarantee sufficient excitation, and \(R_{\mathrm{PE}}\) is therefore not treated as a sufficient condition for excitation. To obtain a bounded calibration factor, we map \(R_{\mathrm{PE}}\) through a bounded transformation to a scaling factor $g_p$:
\begin{equation}
g_p = \frac{R_{\mathrm{PE}}^a}{1 + R_{\mathrm{PE}}^a}, \qquad a > 0,
\end{equation}
with $a = 2$ selected on the tuning split.

\paragraph{Dual-coordinate patch construction.}
We divide each length-$L$ window into $M$ consecutive patches $\{B_b\}_{b=1}^{M}$; when $M$ does not divide $L$, patch boundaries are evenly spaced and rounded so that each patch contains $\lfloor L/M \rfloor$ or $\lceil L/M \rceil$ time steps.
For a window starting at $i$, each patch aggregates the predictive evidence and log-compressed motion evidence:
\begin{equation}
\begin{aligned}
u_{i,b}^{p}(Z)
&=
\frac{1}{|B_b|}
\sum_{\ell\in B_b}
e_{i+\ell}^{p}(Z),
\end{aligned}
\end{equation}
\begin{equation}
\begin{aligned}
u_{i,b}^{m}(Z)
&=
\frac{1}{|B_b|}
\sum_{\ell\in B_b}
\log\left(1+e_{i+\ell}^{m}(Z)\right),
\end{aligned}
\end{equation}

For $k\in\{p,m\}$, let $\mu_k$ and $s_k$ be the median and normalized MAD, stabilized by $10^{-6}$, of all training patch summaries $\{u_{i,b}^{k}(Z^{\mathrm{tr}})\}_{i,b}$. 
We set $\widetilde u_{i,b}^{k}=(u_{i,b}^{k}-\mu_k)/s_k$.
The patch point is
\begin{equation}
\rho_{i,b}(Z)
=
\begin{bmatrix}
g_p\,\widetilde u_{i,b}^{p}(Z)\\
\widetilde u_{i,b}^{m}(Z)
\end{bmatrix}
\in\mathbb R^2,
\end{equation}

The $M$ patch points define the window distribution
\begin{equation}
\label{eq:patch-distribution}
Q_i(Z)
=
\frac{1}{M}
\sum_{b=1}^{M}
\delta_{\rho_{i,b}(Z)},
\end{equation}
We use $Q_i^{\mathrm{tr}}=Q_i(Z^{\mathrm{tr}})$ for reference learning later and $Q_i^{\mathrm{te}}=Q_i(Z^{\mathrm{te}})$ for inference.

\subsection{Barycentric Reference and Transport Scoring}

The training-window distributions
$\mathcal Q_{\mathrm{tr}}
=\{Q_i^{\mathrm{tr}}\}_{i\in\mathcal I_{\mathrm{tr}}}$ form the reference population in the dual-coordinate patch space. 
We summarize them by a single free-support barycentric reference with $M$ uniformly weighted supports, learned through Wasserstein transport:
\begin{equation}
P_\eta
=
\frac{1}{M}
\sum_{n=1}^{M}
\delta_{\eta_n},
\qquad
\eta_n\in\mathbb R^2,
\end{equation}
The $n$-th support is initialized by the coordinate-wise median of the $n$-th patch points across training windows, and all supports are then jointly optimized using these distributions.

For a window distribution $Q_i$, its patch-to-support cost matrix
$\mathbf C_i(\eta)\in\mathbb R^{M\times M}$ is defined by
\begin{equation}
\bigl[\mathbf C_i(\eta)\bigr]_{bn}
=
\frac{1}{2}
\left\|
\rho_{i,b}-\eta_n
\right\|_2^2,
\end{equation}
Each entry measures the cost of matching patch $b$ to reference support $n$. A transport matrix $\boldsymbol\Gamma$ assigns mass to these matches. Because both distributions are uniform over $M$ points, the feasible set is
\begin{equation}
\mathcal{U}_M =
\left\{
\Gamma \in \mathbb{R}_{+}^{M\times M}
\;\middle|\;
\Gamma\mathbf{1}_M
=
\Gamma^{\top}\mathbf{1}_M
=
M^{-1}\mathbf{1}_M
\right\},
\end{equation}

Then, we obtain the entropically regularized transport plan against $\eta$ via Sinkhorn iterations for each window distribution $Q_i$:
\begin{equation}
\begin{aligned}
\boldsymbol\Gamma_i^\star(\eta)
=
\arg\min_{\boldsymbol\Gamma\in\mathcal U_M}
\Biggl[
&\left\langle
\boldsymbol\Gamma,
\mathbf C_i(\eta)
\right\rangle\\
&+
\epsilon_{\mathrm{ot}}
\sum_{b=1}^{M}\sum_{n=1}^{M}
\Gamma_{bn}
\left(
\log\Gamma_{bn}-1
\right)
\Biggr],
\end{aligned}
\end{equation}
where $\epsilon_{\mathrm{ot}}>0$ is the regularization strength.  
The entropy term produces a smooth transport plan; the window-to-reference score uses only the transport cost under this plan:
\begin{equation}
S_{\epsilon}(Q_i,P_\eta)
=
\left\langle
\boldsymbol\Gamma_i^\star(\eta),
\mathbf C_i(\eta)
\right\rangle,
\end{equation}

We learn the barycentric normal reference by minimizing the mean transport cost over the training windows:
\begin{equation}
\begin{aligned}
\eta^\star
&=
\arg\min_{\eta\in\mathbb R^{M\times2}}
\frac{1}{|\mathcal I_{\mathrm{tr}}|}
\sum_{i\in\mathcal I_{\mathrm{tr}}}
S_{\epsilon}
\left(
Q_i^{\mathrm{tr}},
P_\eta
\right),\\
P^\star
&=
P_{\eta^\star},
\end{aligned}
\end{equation}

At test time, $P^\star$ and all quantities estimated from the training data are fixed. The anomaly score of test window $j$ is
\begin{equation}
S_j
=
S_{\epsilon}
\left(
Q_j^{\mathrm{te}},
P^\star
\right)
=
\left\langle
\boldsymbol\Gamma_j^\star(\eta^\star),
\mathbf C_j(\eta^\star)
\right\rangle,
\end{equation}
Averaging $S_j$ over all test windows covering timestamp $t$ gives the final point-wise score $s_t$. The per-window transport complexity is $\mathcal O(I_{\mathrm{sk}}M^2)$ for $I_{\mathrm{sk}}$ Sinkhorn iterations.

\section{Experiments}

\subsection{Experiment Setup}
\subsubsection{Benchmark.} 
We evaluate DTEC on TSB-AD-M, the multivariate track of TSB-AD, which comprises 180 evaluation sequences drawn from 17 multivariate datasets \citep{liu2024elephant}.
Each sequence follows the benchmark train-prefix protocol:
the specified unlabeled prefix is used for fitting, and the
trained detector scores the complete sequence for evaluation. Dataset statistics are provided in Technical Supplement~\ref{sec:supp-datasets}.
\subsubsection{Metrics.} We report AUC-ROC, AUC-PR, VUS-ROC, and VUS-PR. AUC metrics evaluate point-wise ranking quality, while VUS metrics evaluate range-aware ranking over temporal tolerance scales. Following the threshold-free evaluation emphasis of the TSB-AD benchmark, we use these ranking metrics for the main comparison. Each metric is computed per subset and averaged over all 180 subsets, following the protocol of TSB-AD.
\subsubsection{Baselines.}
We compare DTEC with 16 representative baselines, including standard baselines (PCA, KMeansAD, and CNN); 
established MTSAD methods (OmniAnomaly, USAD, EIF, TimesNet, FITS, and iTransformer) \citep{su2019omnianomaly,audibert2020usad,hariri2021eif,wu2023timesnet,xu2024fits,liu2024itransformer};  
and recent methods (CATCH, DADA, CrossAD, STREAM-VAE, MMPAD, PaAno, and TimeRCD) \citep{wu2025catch,shentu2025dada,li2025crossad,ozer2026streamvae,yeh2026mmpad,park2026paano,pmlr-v306-lan26b}. 
We rerun all baselines on the multivariate track of TSB-AD using the same evaluation protocol in TSB-AD benchmark. For methods included in the official TSB-AD codebase, we use the provided implementations with the benchmark's recommended configurations; for the remaining methods, we use their publicly released official code with the configurations recommended in their respective papers or, when unavailable, the repository defaults. Pre-trained methods are evaluated directly using their released checkpoints without retraining. Detailed implementation sources and hyperparameter settings for each baseline are listed in Technical Supplement~\ref{app:baselines}.

\subsubsection{Implementation Details.}
The TSB-AD benchmark provides a separate tuning split independent of the 180 evaluation subsets. All hyperparameters are selected on this split and then fixed across all subsets.
The selected configuration uses window length \(L=100\), patch number \(M=4\), excitation sharpness \(a=2.0\), predictor update steps \(T_{\mathrm{deep}}=30\), barycentric-reference update steps \(T_{\mathrm{bar}}=30\), predictor learning rate \(3\times10^{-3}\), and barycenter learning rate \(0.1\).
We use fixed update steps rather than epochs so that the training budget does not scale with the number of windows.
The DTEC results in Table~\ref{tab:main} are averaged over five random seeds, and all experiments are conducted on an NVIDIA RTX 4060 8GB GPU. The tuning ranges, sub-dataset results and other details are provided in Technical Supplement~\ref{app:implementation}.

\subsection{Main Comparison}

\begin{table}[t]
\centering
\small
\setlength{\tabcolsep}{2.5pt}
\begin{tabular*}{\columnwidth}{
    @{\extracolsep{\fill}}
    l
    cccc
    @{}
}
\toprule
Method (Year) & AUC-PR & AUC-ROC & VUS-PR & VUS-ROC \\
\midrule
PCA                       & 0.24 & 0.68 & 0.27 & 0.71 \\
KMeansAD                  & 0.25 & 0.68 & 0.29 & 0.72 \\
CNN                       & 0.35 &  \underline{0.78} & 0.35 & \textbf{0.81} \\
OmniAnomaly ('19)         & 0.33 &  0.71&  0.32 & 0.71 \\
USAD ('20)                &  0.30& 0.70 & 0.28 & 0.70\\
EIF ('21)                 & 0.26 &  0.63 &0.25  & 0.62 \\
TimesNet ('23)            & 0.33 & 0.67 & 0.33 & 0.70 \\
FITS ('24)                & 0.30 & 0.65 & 0.37 & 0.70 \\
iTransformer ('24)        & 0.36 & 0.69 & 0.34 & 0.69 \\
CATCH ('25)               & 0.33 &  0.70& 0.32 & 0.70  \\
DADA ('25)                & 0.31 & 0.66 & 0.30 & 0.66 \\
CrossAD ('25)             & 0.32 & 0.70 & 0.32 & 0.73 \\
STREAM-VAE ('25)          & \underline{0.39}& 0.76& \underline{0.43}& 0.78 \\
MMPAD ('26)               & 0.31 & 0.74 & 0.35 & 0.76 \\
PaAno ('26)               & 0.38 & 0.76 & \underline{0.43} & \underline{0.79} \\
TimeRCD ('26)             & 0.23 & 0.62 & 0.22 & 0.61 \\
\midrule
\textbf{DTEC (Ours)}
& \textbf{0.49}
& \textbf{0.80}
& \textbf{0.51}
& \textbf{0.81} \\
\bottomrule
\end{tabular*}
\caption{Anomaly detection performance on TSB-AD-M. 
The best and second-best results are shown in bold and underlined, respectively.}
\label{tab:main}
\end{table}

\subsubsection{Detection Performance.}
Table~\ref{tab:main} reports the overall performance of DTEC and the competing MTSAD methods on TSB-AD-M. 
DTEC ranks first on all four evaluation metrics, achieving an AUC-PR of \(0.49\), an AUC-ROC of \(0.80\), a VUS-PR of \(0.51\), and a VUS-ROC of \(0.81\).
Compared with the best baseline for each metric, DTEC improves AUC-PR, AUC-ROC, and VUS-PR by \(25.6\%\), \(2.6\%\), and  \(18.6\%\), respectively.
\begin{figure}[t]
\centering
\includegraphics[width=\columnwidth]{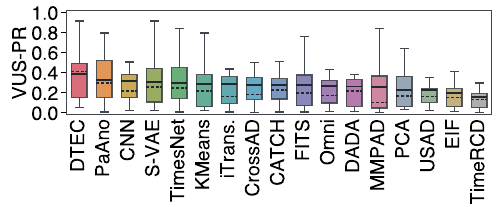}
\caption{Distribution of dataset-family mean VUS-PR on TSB-AD-M. Solid and dashed lines mark the mean and median, respectively.}
\label{fig:subset-vuspr}
\end{figure}
Figure~\ref{fig:subset-vuspr} further presents the distribution of mean VUS-PR across dataset families. 
DTEC obtains the highest mean and median VUS-PR, showing that its strong aggregate performance is also reflected in the central tendency of the family-level results.

\begin{figure}[t]
    \centering
    \includegraphics[width=\columnwidth]{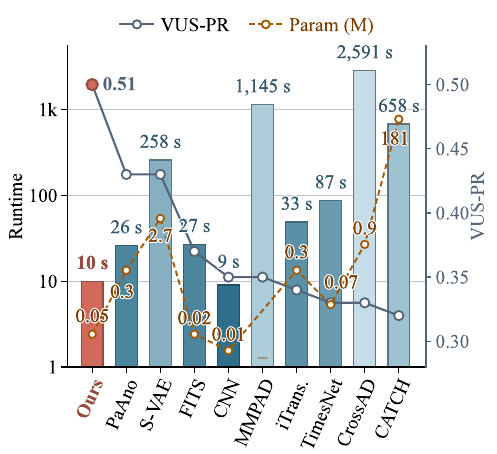}
\caption{Average runtime, VUS-PR, and model parameter count for the ten compared methods on TSB-AD-M. }    \label{fig:runtime}
\end{figure}

\subsubsection{Computational Efficiency.}
Figure~\ref{fig:runtime} compares training-and-inference runtime, VUS-PR, and parameter count under the common evaluation protocol. 
We include the ten methods with the highest VUS-PR from Table~\ref{tab:main} to focus the efficiency comparison on the most competitive baselines.
DTEC averages \(10\) seconds per subset
and \(0.05\) million trainable parameters while attaining \(0.51\) VUS-PR. 
CNN is slightly faster and smaller, with
\(9\) seconds, \(0.01\) million parameters, but \(0.35\) VUS-PR; the remaining eight methods require \(26\)--\(2591\)
seconds. Compared with the lightweight baselines FITS and PaAno, DTEC is $2.7\times$ and $2.6\times$ faster, respectively. Overall, among the ten methods shown in Figure~\ref{fig:runtime}, DTEC achieves the second-lowest runtime and few trainable parameters. The complete results are in Technical Supplement~\ref{app:efficiency}.

\subsection{Ablation Study}
We ablate three design factors of DTEC. (1) Dual-coordinate construction: removing either the predictive coordinate $e_t^p$ or the motion coordinate $e_t^m$. 
(2) Excitation scaling: disabling $g_p$ and keeping the predictive coordinate unscaled. 
(3) Barycentric transport scoring: replacing the learned barycentric reference with a simple mean of training-window distributions (Mean ref.), or replacing the transport cost with an $L_2$-style patch discrepancy ($L_2$ score).

Table~\ref{tab:ablation} shows that every component contributes to performance. Removing \(e^p\) causes the largest drop, from \(0.49\) to \(0.34\) AUC-PR and from
\(0.51\) to \(0.37\) VUS-PR. 
Removing \(e^m\) reduces both PR metrics to \(0.43\) and \(0.44\), supporting the complementarity of motion evidence. 
Removing \(g_p\) yields \(0.43\) AUC-PR and \(0.44\) VUS-PR. 
To localize this effect, we partition the \(180\) evaluation subsets into equal-sized terciles using train-prefix \(R_{\mathrm{PE}}\).
The mean VUS-PR gain over the model without \(g_p\) is \(0.21\) in the low-excitation group but only \(0.01\) and negligible in the medium- and high-excitation groups, respectively. This confirms that the scaling effect of \(g_p\) is concentrated on low-excitation sequences without degrading performance on high-excitation sequences, consistent with its intended design.
The mean-reference and \(L_2\)-score variants also underperform DTEC, supporting barycentric reference construction and transport scoring.

\begin{table}[t]
\centering
\small
\setlength{\tabcolsep}{4.5pt}
\begin{tabular}{@{}lcccc@{}}
\toprule
Variant & AUC-PR & AUC-ROC & VUS-PR & VUS-ROC \\
\midrule
w/o \(e^p\)
& 0.34 & 0.71 & 0.37 & 0.73 \\
w/o \(e^m\)
& 0.43 & 0.77 & 0.44 & 0.77 \\
\midrule
w/o \(g_p\)
& 0.43 & 0.77 & 0.44 & 0.77 \\
\midrule
\(L_2\) score
& 0.45 & 0.78 & 0.47 & 0.79 \\
Mean ref.
& 0.42 & 0.74 & 0.45 & 0.76 \\
\midrule
DTEC
& \textbf{0.49} & \textbf{0.80} & \textbf{0.51} & \textbf{0.81} \\
\bottomrule
\end{tabular}
\caption{Ablation study on TSB-AD-M. Best results are highlighted in bold.}
\label{tab:ablation}
\end{table}

\subsection{Sensitivity Analysis}

We vary the excitation sharpness \(a\) and patch number \(M\) individually around the configuration selected on the TSB-AD
tuning split. 
Both hyperparameters are fixed before evaluation.
Table~\ref{tab:sensitivity} reports the results.
The excitation sharpness has a clear optimum at \(a=2\): smaller values flatten the excitation-dependent scaling, whereas larger values make it overly sharp.
Performance remains stable for \(M\in\{2,4,8\}\), while \(M=1\) removes localized heterogeneity and \(M=16\) over-fragments the window evidence.

\begin{table}[t]
\centering
\small
\setlength{\tabcolsep}{2.8pt}
\begin{tabular}{@{}ccrrrr@{}}
\toprule
Parameter & Value & AUC-PR & AUC-ROC & VUS-PR & VUS-ROC \\
\midrule
\multirow[c]{5}{*}{\(a\)} & \(0.5\) & 0.42 & 0.77 & 0.43 & 0.77 \\
      & \(1.0\) & 0.42 & 0.77 & 0.44 & 0.77 \\
      & \(\mathbf{2.0}\) & \(\mathbf{0.49}\) & \(\mathbf{0.80}\)
      & \(\mathbf{0.51}\) & \(\mathbf{0.81}\) \\
      & \(3.0\) & 0.46 & 0.78 & 0.48 & 0.78 \\
      & \(4.0\) & 0.44 & 0.77 & 0.46 & 0.77 \\
\midrule
\multirow[c]{5}{*}{\(M\)} & \(1\)  & 0.45 & 0.78 & 0.47 & 0.79 \\
      & \(2\)  & 0.47 & 0.79 & 0.49 & 0.79 \\
      & \(\mathbf{4}\) & \(\mathbf{0.49}\) & \(\mathbf{0.80}\)
      & \(\mathbf{0.51}\) & \(\mathbf{0.81}\) \\
      & \(8\)  & 0.48 & 0.79 & 0.50 & 0.80 \\
      & \(16\) & 0.42 & 0.75 & 0.44 & 0.76 \\
\bottomrule
\end{tabular}
\caption{
Sensitivity analysis for the excitation sharpness \(a\)
and patch number \(M\). Values with the best performance are shown in bold.
}
\label{tab:sensitivity}
\end{table}

\section{Conclusion}

DTEC improves forecasting-based MTSAD by introducing an adjacent-variation-aware anomaly detection mechanism that avoids using prediction errors as the sole evidence for anomaly decisions. 
DTEC uses a dual-coordinate method to model adjacent variation and calibrate and supplement prediction error evidence at the overall and local levels: the predictive coordinate uses the overall adjacent variation of the training data to calibrate prediction error evidence, while the motion coordinate characterizes downward deviations of local adjacent variation from the training distribution. 
Experiments on TSB-AD-M show that DTEC achieves the highest performance on all four evaluation metrics among the compared methods while maintaining low runtime and parameter count. The current formulation uses a global excitation ratio and a permutation-invariant patch distribution; future work will explore variable-wise and temporally adaptive excitation modeling together with order-aware patch representations.

\section*{Acknowledgments}
This research was supported by the National Natural Science Foundation of China under Grant No.~U2468207, the Natural Science Foundation of Sichuan Province under Grant No.~2026NSFSC1454, the Chengdu Key R\&D Support \mbox{Program} Project under Grant NO.~\mbox{2026-YF08-00330-GX}, the Major Basic Research Project of Shandong Provincial Natural Science Foundation under Grant No.~ZR2024ZD03, and the Fundamental Research Funds for the Central Universities under Grant No.~2682026ZT007 and No.~2682026CX009.

{\small
    \bibliography{aaai2027}
}

\clearpage
\appendix
\section*{Technical Supplement}
\setcounter{secnumdepth}{2}
\setcounter{equation}{0}
\setcounter{figure}{0}
\setcounter{table}{0}
\renewcommand{\theequation}{S\arabic{equation}}
\renewcommand{\thefigure}{S\arabic{figure}}
\renewcommand{\thetable}{S\arabic{table}}

\section{Derivation of the Excitation Ratio and Bounded Transformation}
\label{app:pe-proxy}

\paragraph{Persistence of excitation.}
Persistence of excitation (PE) is a classical data-richness
condition in system identification. Let
\(z_t\in\mathbb{R}^{D}\), \(t=1,\ldots,T\), denote the
standardized training sequence, where
\(T=T_{\mathrm{tr}}\). The finite-sequence PE condition is
defined through the depth-\(K\) block Hankel matrix
\begin{equation}
\mathcal{H}_K(z)
=
\begin{bmatrix}
z_1 & \cdots & z_{T-K+1}\\
\vdots & \ddots & \vdots\\
z_K & \cdots & z_T
\end{bmatrix}
\in\mathbb{R}^{KD\times(T-K+1)}\,,
\label{eq:app-hankel}
\end{equation}
The finite sequence is persistently exciting of order \(K\)
when \(\mathcal{H}_K(z)\) has full row rank, so that its \(KD\) rows are linearly independent:
\begin{equation}
\operatorname{rank}\!\left(\mathcal{H}_K(z)\right)
=
KD\,,
\label{eq:app-formal-pe}
\end{equation}
equivalently,
\begin{equation}
\mathcal{H}_K(z)\mathcal{H}_K(z)^{\top}
\succ
0\,,
\label{eq:app-formal-pe-gramian}
\end{equation}
which requires \(T-K+1\ge KD\).

Classical system-identification theory imposes PE on an
exogenous input sequence used to excite the system. In
DTEC, \(z_t\) is an uncontrolled multivariate observation.
We use its Hankel structure only to derive a train-only calibration statistic for the predictive coordinate. 
Formal PE still requires the full-rank condition in
Eq.~\eqref{eq:app-formal-pe}, while system identifiability
also depends on the assumed dynamics, excitation channel,
and observability conditions.

\paragraph{Order-two difference representation.}
The predictive coordinate uses next-step prediction errors,
so we set \(K=2\), the smallest depth containing an
observation and its next time step. Define
\begin{align}
Z_-
&=
[z_1,\ldots,z_{T-1}]\,,
\label{eq:app-zminus}\\
Z_+
&=
[z_2,\ldots,z_T]\,,
\label{eq:app-zplus}\\
\Delta Z
&=
Z_+-Z_-\,,
\label{eq:app-delta-z}
\end{align}
which gives
\begin{equation}
\mathcal{H}_2(z)
=
\begin{bmatrix}
Z_-\\
Z_+
\end{bmatrix}\,,
\label{eq:app-hankel-two}
\end{equation}
To isolate the adjacent differences used by DTEC, we rewrite the
order-two Hankel matrix from \((Z_-,Z_+)\) into
\((Z_-,\Delta Z)\). Let \(I_D\) and \(0_D\) denote the
\(D\times D\) identity and zero matrices, and define
\begin{equation}
A_D
=
\begin{bmatrix}
I_D & 0_D\\
-I_D & I_D
\end{bmatrix}\,,
\label{eq:app-difference-map}
\end{equation}
then
\begin{equation}
A_D\mathcal{H}_2(z)
=
\begin{bmatrix}
Z_-\\
Z_+-Z_-
\end{bmatrix}
=
\begin{bmatrix}
Z_-\\
\Delta Z
\end{bmatrix}\,.
\label{eq:app-difference-transform}
\end{equation}
This transformation preserves \(Z_-\) and replaces \(Z_+\)
with the adjacent difference \(\Delta Z\). Since
\(Z_+=Z_-+\Delta Z\), the original Hankel matrix can be
recovered exactly, so no information is lost. Equivalently,
\(A_D\) is invertible, and the transformation does not change
the matrix rank:
\begin{equation}
\operatorname{rank}\!\left(\mathcal{H}_2(z)\right)
=
\operatorname{rank}
\begin{bmatrix}
Z_-\\
\Delta Z
\end{bmatrix}\,.
\label{eq:app-rank-invariance}
\end{equation}
Therefore, order-two PE requires the difference block to have
full row rank:
\begin{equation}
\operatorname{rank}(\Delta Z)
=
D\,.
\label{eq:app-delta-rank}
\end{equation}
This condition identifies \(\Delta Z\) as the block that
carries the adjacent variation in the order-two Hankel
representation. 
DTEC therefore quantifies this variation through the average squared adjacent difference relative to the average squared magnitude.

\paragraph{Excitation ratio.}
Accordingly, DTEC measures the magnitude of the adjacent variation block \(\Delta Z\) using its average squared adjacent difference,
\begin{align}
E_{\Delta}
&=
\frac{\lVert\Delta Z\rVert_F^2}
{D(T-1)}\,,
\label{eq:app-transition-energy}\\
E_{\Delta}
&=
\frac{1}{D(T-1)}
\sum_{t=2}^{T}
\lVert z_t-z_{t-1}\rVert_2^2\,,
\label{eq:app-transition-energy-sum}
\end{align}
The same average squared adjacent difference can represent different relative
variation under different signal magnitudes. We therefore
normalize \(E_{\Delta}\) by the average squared magnitude \(E_z\).
The resulting dimensionless ratio is the excitation ratio \(R_{\mathrm{PE}}\):
\begin{align}
E_z
&=
\frac{1}{DT}
\sum_{t=1}^{T}
\lVert z_t\rVert_2^2\,,
\label{eq:app-state-energy}\\
R_{\mathrm{PE}}
&=
\frac{E_{\Delta}}
{E_z+\epsilon_E}\,,
\qquad
\epsilon_E>0\,,
\label{eq:app-rpe}
\end{align}
Both \(E_{\Delta}\) and \(E_z\) scale quadratically under
\(z_t\mapsto c z_t\) for \(c\neq 0\), so the ratio is scale
invariant when \(\epsilon_E=0\). Under the training
standardization used by DTEC, \(E_z\) is approximately one
for non-degenerate variables. The stabilizer \(\epsilon_E\)
keeps the ratio finite when \(E_z\) is near zero.

\paragraph{One-sided order-two excitation bound.}
Define the normalized order-two Hankel Gramian
\begin{equation}
G_2
=
\frac{1}{T-1}
\mathcal{H}_2(z)\mathcal{H}_2(z)^{\top}\,,
\label{eq:app-hankel-gramian}
\end{equation}
then
\begin{equation}
\frac{\lambda_{\min}(G_2)}
{E_z+\epsilon_E}
\le
\frac{R_{\mathrm{PE}}}{2}\,,
\label{eq:app-normalized-pe-bound}
\end{equation}

\paragraph{Proof.}
For any \(u\in\mathbb{R}^{D}\) with
\(\lVert u\rVert_2=1\), define
\begin{equation}
w(u)
=
\frac{1}{\sqrt{2}}
\begin{bmatrix}
u\\
-u
\end{bmatrix}\,,
\label{eq:app-test-direction}
\end{equation}
whose Rayleigh quotient is
\begin{equation}
w(u)^{\top}G_2w(u)
=
\frac{
\lVert u^{\top}\Delta Z\rVert_2^2
}{
2(T-1)
}\,,
\label{eq:app-rayleigh}
\end{equation}
The vectors \(w(u)\) form a subset of the unit sphere in
\(\mathbb{R}^{2D}\), hence
\begin{equation}
\lambda_{\min}(G_2)
\le
\frac{
\lambda_{\min}
\!\left(
\Delta Z\Delta Z^{\top}
\right)
}{
2(T-1)
}\,,
\label{eq:app-restricted-rayleigh}
\end{equation}
For every positive semidefinite \(D\times D\) matrix \(B\),
\begin{equation}
\lambda_{\min}(B)
\le
\frac{\operatorname{tr}(B)}{D}\,,
\label{eq:app-trace-bound}
\end{equation}
so
\begin{equation}
\lambda_{\min}
\!\left(
\Delta Z\Delta Z^{\top}
\right)
\le
\frac{\lVert\Delta Z\rVert_F^2}{D}\,,
\label{eq:app-delta-eigen-bound}
\end{equation}
and therefore
\begin{equation}
\lambda_{\min}(G_2)
\le
\frac{\lVert\Delta Z\rVert_F^2}
{2D(T-1)}
=
\frac{E_{\Delta}}{2}\,,
\label{eq:app-pe-bound}
\end{equation}
Dividing Eq.~\eqref{eq:app-pe-bound} by
\(E_z+\epsilon_E\) proves
Eq.~\eqref{eq:app-normalized-pe-bound},
\hfill\(\square\)

Equation~\eqref{eq:app-normalized-pe-bound} gives the
necessary-condition interpretation used by DTEC. For any
\(\gamma>0\),
\begin{equation}
\frac{\lambda_{\min}(G_2)}
{E_z+\epsilon_E}
\ge
\gamma
\quad\Longrightarrow\quad
R_{\mathrm{PE}}
\ge
2\gamma\,,
\label{eq:app-necessary-rpe}
\end{equation}
so a small \(R_{\mathrm{PE}}\) forces the normalized minimum
eigenvalue of \(G_2\) to be small. A large
\(R_{\mathrm{PE}}\) provides no corresponding guarantee
because the scalar averages over variables and time and
omits directional independence and higher-order lag
information.

\paragraph{Persistence predictor interpretation.}
Consider the persistence predictor
\begin{equation}
\widehat z_t^{\mathrm{pers}}
=
z_{t-1}\,,
\label{eq:app-persistence-predictor}
\end{equation}
with training mean-squared error
\begin{equation}
\mathcal{L}_{\mathrm{pers}}
=
\frac{1}{D(T-1)}
\sum_{t=2}^{T}
\left\lVert
z_t-\widehat z_t^{\mathrm{pers}}
\right\rVert_2^2\,,
\label{eq:app-persistence-loss}
\end{equation}
Substitution of Eq.~\eqref{eq:app-persistence-predictor}
gives
\begin{equation}
\mathcal{L}_{\mathrm{pers}}
=
E_{\Delta}\,,
\label{eq:app-persistence-error}
\end{equation}
and consequently
\begin{equation}
R_{\mathrm{PE}}
=
\frac{\mathcal{L}_{\mathrm{pers}}}
{E_z+\epsilon_E}\,,
\label{eq:app-rpe-persistence}
\end{equation}
Thus, \(R_{\mathrm{PE}}\) is the prediction error of the persistence predictor
normalized by the average squared magnitude. A small value means that
adjacent-value persistence alone already attains low
prediction errors. Small prediction errors can
then arise from adjacent-value persistence, which lowers their value
as anomaly evidence.

\paragraph{Bounded transformation and scaling factor.}
The excitation ratio \(R_{\mathrm{PE}}\) is mapped to a bounded
scaling factor by
\begin{equation}
g_p(R)
=
\frac{R^a}{1+R^a}\,,
\qquad
R=R_{\mathrm{PE}}\,,
\qquad
a>0\,,
\label{eq:app-gauge}
\end{equation}
The dimensionless midpoint is fixed at \(R=1\), which
corresponds to \(E_{\Delta}=E_z+\epsilon_E\). The map
satisfies
\begin{equation}
g_p(0)
=
0\,,
\qquad
g_p(1)
=
\frac{1}{2}\,,
\qquad
\lim_{R\to\infty}g_p(R)
=
1\,,
\label{eq:app-gauge-limits}
\end{equation}
For \(R>0\),
\begin{equation}
g_p'(R)
=
\frac{aR^{a-1}}
{(1+R^a)^2}
>
0\,,
\label{eq:app-gauge-derivative}
\end{equation}
and
\begin{equation}
\frac{\mathrm{d}g_p}
{\mathrm{d}\log R}
=
a\,g_p(R)
\bigl(
1-g_p(R)
\bigr)\,,
\label{eq:app-log-slope}
\end{equation}
so \(a\) controls the log-scale sharpness, with maximum
slope \(a/4\) at \(R=1\). The experiments use \(a=2\),
selected on the tuning split.

Let \(v=(v^p,v^m)^{\top}\) and
\(v'=(v^{p\prime},v^{m\prime})^{\top}\) be two normalized
dual-coordinate patch summaries, and let
\(\Delta v^p=v^p-v^{p\prime}\) and
\(\Delta v^m=v^m-v^{m\prime}\). The scaled squared ground cost is
\begin{equation}
c_{g_p}(v,v')
=
\frac{1}{2}
\left\lVert
\operatorname{diag}(g_p,1)
(v-v')
\right\rVert_2^2\,,
\label{eq:app-gauged-cost}
\end{equation}
which expands to
\begin{equation}
c_{g_p}(v,v')
=
\frac{1}{2}
\left[
g_p^2(\Delta v^p)^2
+
(\Delta v^m)^2
\right]\,,
\label{eq:app-gauged-cost-expanded}
\end{equation}
A small \(R_{\mathrm{PE}}\) therefore reduces the
contribution of the predictive coordinate quadratically before barycentric
reference learning and test-window scoring. The two
constructions based on adjacent differences serve distinct roles:
\(R_{\mathrm{PE}}\) is a global statistic from the full
training sequence, while \(e_t^m\) is a timestamp-wise
multi-scale lower-tail deviation score.

In summary, \(R_{\mathrm{PE}}\) is a train-only excitation ratio with two exact foundations:
the order-two Hankel bound in
Eq.~\eqref{eq:app-normalized-pe-bound} and the
persistence-predictor identity in
Eq.~\eqref{eq:app-rpe-persistence}.

\section{Dataset Statistics}
\label{sec:supp-datasets}

We evaluate DTEC on 180 multivariate time-series subsets drawn from 17 dataset families in TSB-AD-M. 
Table~\ref{tab:supp-datasets} summarizes the characteristics of each family, where all statistics are arithmetic averages over the subsets within that family.

\begin{table*}[!t]
\centering
\small
\setlength{\tabcolsep}{2.0pt}
\renewcommand{\arraystretch}{1.08}
\begin{tabular*}{\textwidth}{@{\extracolsep{\fill}}lcccccccc@{}}
\toprule
Dataset &
Subsets &
\shortstack{Avg.\\dim.} &
\shortstack{Avg. total\\length} &
\shortstack{Avg. train\\length} &
\shortstack{Avg. test\\length} &
\shortstack{Avg. \\anomalies} &
\shortstack{Avg. anomaly\\length} &
\shortstack{Anomaly\\ratio (\%)} \\
\midrule
CATSv2      & 5  & 17.0  & 208,000.0 & 28,918.2 & 179,081.8 &   8.8 &   750.0 &  3.1 \\
CreditCard  & 1  & 29.0  & 284,807.0 &    500.0 & 284,307.0 & 465.0 &     1.1 &  0.2 \\
Daphnet     & 1  &  9.0  &  38,774.0 &  9,693.0 &  29,081.0 &   6.0 &   384.3 &  5.9 \\
Exathlon    & 25 & 20.2  &  58,858.2 & 10,996.8 &  47,861.4 &   4.2 & 1,339.1 &  9.6 \\
GECCO       & 1  &  9.0  & 138,521.0 & 16,165.0 & 122,356.0 &  51.0 &    33.8 &  1.2 \\
GHL         & 23 & 19.0  & 198,914.0 & 49,290.8 & 149,623.3 &   2.1 & 1,013.0 &  1.1 \\
Genesis     & 1  & 18.0  &  16,220.0 &  4,055.0 &  12,165.0 &   3.0 &    16.7 &  0.3 \\
LTDB        & 4  &  2.3  & 100,000.0 &  5,030.0 &  94,970.0 & 106.3 &   127.5 & 15.4 \\
MITDB       & 11 &  2.0  & 374,545.5 & 43,681.4 & 330,864.1 &  17.6 & 2,114.3 &  3.2 \\
MSL         & 14 & 55.0  &   2,955.7 &    749.8 &   2,205.9 &   1.4 &   109.6 &  5.3 \\
OPPORTUNITY & 7  & 248.0 &  15,906.9 &  1,506.1 &  14,400.7 &   1.4 &   403.4 &  4.5 \\
PSM         & 1  & 25.0  & 217,624.0 & 50,000.0 & 167,624.0 &  72.0 &   338.6 & 11.2 \\
SMAP        & 25 & 25.0  &   7,827.6 &  1,950.8 &   5,876.8 &   1.2 &   198.3 &  2.9 \\
SMD         & 20 & 38.0  &  25,153.0 &  3,329.5 &  21,823.5 &   8.9 &    98.4 &  3.4 \\
SVDB        & 28 &  2.0  & 211,071.4 & 13,948.2 & 197,123.3 &  71.0 &   281.2 &  5.0 \\
SWaT        & 2  & 58.5  & 207,457.5 & 13,724.5 & 193,733.0 &  16.5 & 1,093.6 & 12.9 \\
TAO         & 11 &  3.0  &  10,000.0 &    500.0 &   9,500.0 & 774.9 &     1.1 &  8.6 \\
\bottomrule
\end{tabular*}
\caption{Statistics of the 17 dataset families in TSB-AD-M. Each row reports averages over the subsets within that family.}
\label{tab:supp-datasets}

\vspace{4pt}

\end{table*}

\begin{figure*}[t]
\centering
\includegraphics[width=\textwidth]{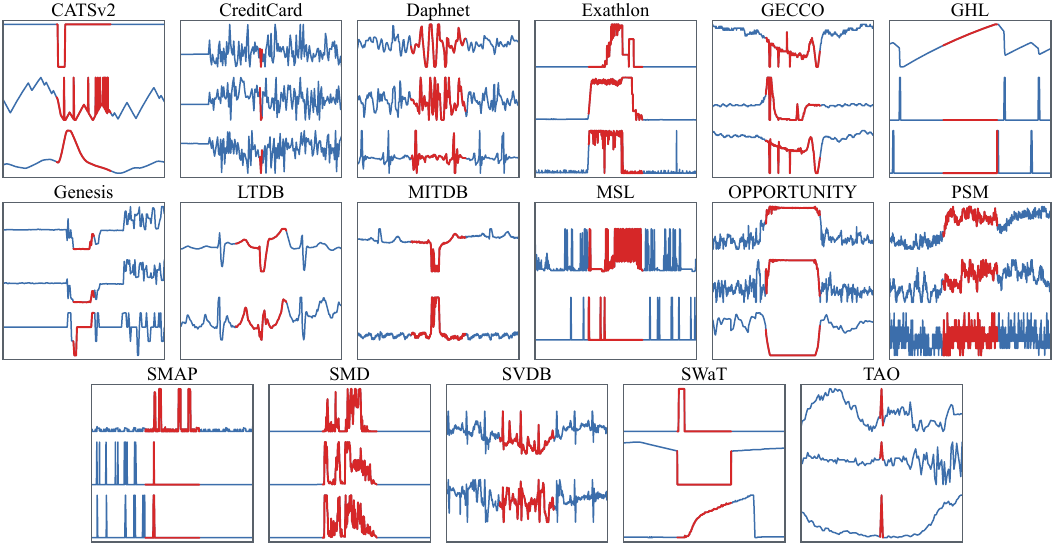}
\caption{Representative multivariate sequences from the 17 dataset
families in TSB-AD-M. Each panel shows selected variables around an
anomalous interval, with anomalous segments highlighted in red.}
\label{fig:supp-dataset-overview}
\end{figure*}

Figure~\ref{fig:supp-dataset-overview} provides representative examples from the 17 dataset families.

\section{Baselines Details}
\label{app:baselines}
\subsection{Implementation Sources}

Here specifies the implementation source used for each baseline. 
PCA, KMeansAD, CNN, OmniAnomaly, USAD, EIF, TimesNet, FITS, STREAM-VAE, and MMPAD were implemented using the code provided by the official TSB-AD benchmark. 
iTransformer used the official implementation from the Time-Series-Library with its anomaly-detection configuration. 
CATCH used the official CATCH implementation. 
DADA used the official DADA implementation and its released checkpoint for inference without fine-tuning. 
CrossAD used the official CrossAD implementation, because the repository does not provide a TSB-AD-M configuration, we used its Basic-CrossAD model with the provided TSB-AD-U configuration. 
PaAno used the official multivariate implementation from PaAno. 
TimeRCD used the implementation and released checkpoint from its official repository.

\subsection{Hyperparameter Settings}

We report the exact hyperparameter settings used for each baseline. 
For methods included in the official TSB-AD codebase, we use the benchmark's recommended configurations; for the remaining methods, we use the configurations recommended in their respective papers or, when unavailable, the repository defaults.

\noindent\textbf{PCA.}
n\_components = 0.25;
slidingWindow = 100;
random\_state = 2024.\par

\noindent\textbf{KMeansAD.}
n\_clusters = 10;
window\_size = 40;
stride = 1;
normalize = True;
n\_jobs = 1;
random\_state = 2024.\par

\noindent\textbf{EIF.}
n\_trees = 100;
max\_samples = 256;
extension\_level = channels-1;
tree\_limit = 8;
seed = 2024.\par

\noindent\textbf{MMPAD.}
n\_dim = 0.7;
n\_neighbor = 15;
periodicity = 1;
sorting\_place = pre;
mode = discord;
post\_processing = 2;
backend = auto;
budget\_mode = downsample;
random\_state = 2024.\par

\noindent\textbf{CNN.}
window\_size = 50;
num\_channel = [32,32,40];
pred\_len = 1;
batch\_size = 128;
epochs = 50;
lr = 8e-4;
validation\_size = 0.2;
patience = 3;
optimizer = Adam;
scheduler = StepLR(5,0.75);
seed = 2024.\par

\noindent\textbf{OmniAnomaly.}
win\_size = 5;
batch\_size = 128;
epochs = 50;
patience = 3;
delta = 1e-4;
lr = 2e-3;
weight\_decay = 1e-5;
hidden = 32;
latent = 8;
planar\_flow = 20;
beta = 0.01;
validation\_size = 0.2;
scheduler = StepLR(5,0.9);
seed = 2024.\par

\noindent\textbf{USAD.}
win\_size = 5;
batch\_size = 128;
epochs = 10;
patience = 3;
delta = 1e-4;
lr = 1e-4;
weight\_decay = 1e-5;
hidden = 16;
latent = 5;
validation\_size = 0.2;
score\_weight = [0.1,0.9];
scheduler = StepLR(5,0.9);
seed = 2024.\par

\noindent\textbf{TimesNet.}
win\_size = 96;
d\_model = 8;
d\_ff = 16;
e\_layers = 1;
top\_k = 3;
num\_kernels = 6;
dropout = 0.1;
batch\_size = 128;
epochs = 50;
lr = 1e-4;
validation\_size = 0.2;
patience = 3;
optimizer = Adam;
seed = 2024.\par

\noindent\textbf{FITS.}
win\_size = 100;
DSR = 4;
individual = True;
cut\_freq = 12;
batch\_size = 128;
epochs = 50;
lr = 1e-3;
validation\_size = 0.2;
patience = 3;
optimizer = Adam;
scheduler = StepLR(5,0.75);
seed = 2024.\par

\noindent\textbf{STREAM-VAE.}
win\_size = 100;
latent\_dim = 64;
hidden\_dim = 256;
batch\_size = 128;
epochs = 50;
patience = 10;
lr = 1e-3;
validation\_size = 0.2;
target\_kl = 100;
event\_l1\_weight = 1e-3;
optimizer = AdamW;
weight\_decay = 1e-5;
beta = adaptive;
seed = 2024.\par

\noindent\textbf{iTransformer.}
seq\_len = 100;
d\_model = 128;
d\_ff = 128;
e\_layers = 3;
n\_heads = 8;
dropout = 0.1;
epochs = 10;
patience = 3;
lr = 1e-4;
lradj = type1;
batch\_size = 128;
validation\_size = 0.2;
seed = 2024.\par

\noindent\textbf{CATCH.}
seq\_len = 192;
patch\_size = 16;
patch\_stride = 8;
inference\_patch = 32;
inference\_stride = 1;
d\_model = 128;
d\_ff = 256;
e\_layers = 3;
n\_heads = 2;
cf\_dim = 64;
head\_dim = 64;
dropout = 0.2;
head\_dropout = 0.1;
lr = 1e-4;
Mlr = 1e-5;
epochs = 3;
batch\_size = 128;
patience = 3;
revin = 1;
affine = 0;
auxi\_loss = MAE;
auxi\_mode = fft;
auxi\_lambda = 0.005;
score\_lambda = 0.05;
regular\_lambda = 0.5;
temp = 0.07;
seed = 2021.\par

\noindent\textbf{DADA.}
seq\_len = 100;
step = 100;
copies = 10;
norm = 0;
seed = 2024.\par

\noindent\textbf{CrossAD.}
seq\_len = 96;
patch\_len = 3;
ms\_kernels = [32,16,8,4,2];
ms\_method = average\_pooling;
topk = 10;
n\_query = 3;
query\_len = 5;
bank\_size = 8;
decay = 0.95;
e\_layers = 1;
d\_layers = 2;
m\_layers = 1;
n\_heads = 4;
d\_model = 128;
activation = gelu;
epochs = 20;
batch\_size = 32;
optimizer = Adam;
lr = 1e-4;
lradj = type1;
patience = 3.\par

\noindent\textbf{PaAno.}
patch\_size = 96;
num\_iters = 100;
batch\_size = 512;
lr = 1e-4;
use\_revin = True;
affine = False;
channels = [128,256,128,64];
kernels = [7,5,3,3];
projection\_dim = 256;
seed = 2027.\par

\noindent\textbf{TimeRCD.}
patch\_size = 32;
win\_size = 5000;
batch\_size = 1;
random\_mask = True;
size = full;
device = 0.\par

\section{Implementation Details}
\label{app:implementation}

\subsection{Hyperparameter Tuning}
\label{app:tuning}

All hyperparameter sweeps were conducted exclusively on the official TSB-AD
Tuning Split, which is provided as a dedicated split separate from the
evaluation data. In Table~\ref{tab:tuning-results}, \(a\) denotes the
excitation sharpness, \(M\) the number of patches,
\(T_{\mathrm{deep}}\) the number of predictor update steps,
\(T_{\mathrm{bar}}\) the number of barycentric-reference update steps, \(L\)
the window length, \(\mathrm{lr}_{\mathrm{deep}}\) the predictor learning rate, and
\(\mathrm{lr}_{\mathrm{bar}}\) the barycenter learning rate. Bold hyperparameter
values indicate the settings selected for evaluation.
When a metric is maximized by a larger setting only marginally, we select the smaller value that keeps the training budget bounded, prioritizing VUS-PR as the primary metric.

\begin{table*}[t]
\centering
\small
\setlength{\abovecaptionskip}{2pt}
\setlength{\tabcolsep}{1.0pt}
\renewcommand{\arraystretch}{1.08}
\begin{tabular*}{\textwidth}{@{\extracolsep{\fill}}lccc@{}}
\toprule
& \(a\) & \(M\) & \(T_{\mathrm{deep}}\) \\
\cmidrule(lr){2-2}
\cmidrule(lr){3-3}
\cmidrule(lr){4-4}
&
\begin{tabular}{@{}ccccc@{}}
0.5 & 1.0 & \textbf{2.0} & 3.0 & 4.0
\end{tabular}
&
\begin{tabular}{@{}ccccc@{}}
1 & 2 & \textbf{4} & 8 & 16
\end{tabular}
&
\begin{tabular}{@{}cccccc@{}}
10 & 20 & \textbf{30} & 40 & 50 & 100
\end{tabular} \\
\midrule
AUC-PR
&
\begin{tabular}{@{}ccccc@{}}
0.43 & 0.43 & 0.45 & 0.38 & 0.37
\end{tabular}
&
\begin{tabular}{@{}ccccc@{}}
0.41 & 0.44 & 0.47 & 0.45 & 0.48
\end{tabular}
&
\begin{tabular}{@{}cccccc@{}}
0.45 & 0.47 & 0.47 & 0.45 & 0.45 & 0.48
\end{tabular} \\
AUC-ROC
&
\begin{tabular}{@{}ccccc@{}}
0.78 & 0.78 & 0.81 & 0.78 & 0.76
\end{tabular}
&
\begin{tabular}{@{}ccccc@{}}
0.79 & 0.81 & 0.81 & 0.81 & 0.79
\end{tabular}
&
\begin{tabular}{@{}cccccc@{}}
0.80 & 0.80 & 0.81 & 0.80 & 0.80 & 0.80
\end{tabular} \\
VUS-PR
&
\begin{tabular}{@{}ccccc@{}}
0.49 & 0.49 & 0.54 & 0.47 & 0.46
\end{tabular}
&
\begin{tabular}{@{}ccccc@{}}
0.49 & 0.53 & 0.56 & 0.54 & 0.56
\end{tabular}
&
\begin{tabular}{@{}cccccc@{}}
0.53 & 0.56 & 0.56 & 0.54 & 0.54 & 0.57
\end{tabular} \\
VUS-ROC
&
\begin{tabular}{@{}ccccc@{}}
0.82 & 0.83 & 0.86 & 0.84 & 0.82
\end{tabular}
&
\begin{tabular}{@{}ccccc@{}}
0.84 & 0.86 & 0.86 & 0.86 & 0.84
\end{tabular}
&
\begin{tabular}{@{}cccccc@{}}
0.84 & 0.85 & 0.86 & 0.85 & 0.85 & 0.85
\end{tabular} \\
\bottomrule
\end{tabular*}

\vspace{6pt}

\begin{tabular*}{\textwidth}{@{\extracolsep{\fill}}lcccc@{}}
\toprule
& \(T_{\mathrm{bar}}\) & \(L\) & \(\mathrm{lr}_{\mathrm{deep}}\) & \(\mathrm{lr}_{\mathrm{bar}}\) \\
\cmidrule(lr){2-2}
\cmidrule(lr){3-3}
\cmidrule(lr){4-4}
\cmidrule(lr){5-5}
&
\begin{tabular}{@{}cccccc@{}}
10 & 20 & \textbf{30} & 40 & 50 & 100
\end{tabular}
&
\begin{tabular}{@{}cccc@{}}
25 & 50 & \textbf{100} & 150
\end{tabular}
&
\begin{tabular}{@{}ccc@{}}
\(3{\times}10^{-4}\) & \(1{\times}10^{-3}\) & \(\mathbf{3{\times}10^{-3}}\)
\end{tabular}
&
\begin{tabular}{@{}ccc@{}}
0.02 & 0.05 & \textbf{0.10}
\end{tabular} \\
\midrule
AUC-PR
&
\begin{tabular}{@{}cccccc@{}}
0.47 & 0.47 & 0.48 & 0.48 & 0.48 & 0.48
\end{tabular}
&
\begin{tabular}{@{}cccc@{}}
0.38 & 0.47 & 0.49 & 0.48
\end{tabular}
&
\begin{tabular}{@{}ccc@{}}
0.47 & 0.49 & 0.49
\end{tabular}
&
\begin{tabular}{@{}ccc@{}}
0.49 & 0.49 & 0.50
\end{tabular} \\
AUC-ROC
&
\begin{tabular}{@{}cccccc@{}}
0.80 & 0.80 & 0.81 & 0.80 & 0.80 & 0.81
\end{tabular}
&
\begin{tabular}{@{}cccc@{}}
0.76 & 0.81 & 0.84 & 0.84
\end{tabular}
&
\begin{tabular}{@{}ccc@{}}
0.83 & 0.84 & 0.84
\end{tabular}
&
\begin{tabular}{@{}ccc@{}}
0.84 & 0.84 & 0.84
\end{tabular} \\
VUS-PR
&
\begin{tabular}{@{}cccccc@{}}
0.56 & 0.57 & 0.57 & 0.57 & 0.57 & 0.57
\end{tabular}
&
\begin{tabular}{@{}cccc@{}}
0.47 & 0.56 & 0.58 & 0.57
\end{tabular}
&
\begin{tabular}{@{}ccc@{}}
0.56 & 0.58 & 0.58
\end{tabular}
&
\begin{tabular}{@{}ccc@{}}
0.58 & 0.58 & 0.58
\end{tabular} \\
VUS-ROC
&
\begin{tabular}{@{}cccccc@{}}
0.85 & 0.85 & 0.86 & 0.85 & 0.85 & 0.86
\end{tabular}
&
\begin{tabular}{@{}cccc@{}}
0.82 & 0.86 & 0.88 & 0.86
\end{tabular}
&
\begin{tabular}{@{}ccc@{}}
0.87 & 0.88 & 0.86
\end{tabular}
&
\begin{tabular}{@{}ccc@{}}
0.88 & 0.86 & 0.87
\end{tabular} \\
\bottomrule
\end{tabular*}
\caption{Tuning results for all hyperparameters.}
\label{tab:tuning-results}
\end{table*}

\subsection{Results by Dataset Family}
\label{app:datasets}

Table~\ref{tab:dataset-results} reports DTEC's performance for each of the 17 dataset families in TSB-AD-M. For families containing multiple subsets, each metric is averaged over all subsets within that family. The overall row averages all 180 evaluation subsets.

\begin{table}[t]
\centering
\small
\setlength{\tabcolsep}{3.0pt}
\renewcommand{\arraystretch}{1.08}
\begin{tabular}{lcccc}
\toprule
Dataset & AUC-PR & AUC-ROC & VUS-PR & VUS-ROC \\
\midrule
Genesis     & 0.02 & 0.91 & 0.05 & 0.91 \\
MSL         & 0.42 & 0.80 & 0.47 & 0.81 \\
Daphnet     & 0.42 & 0.95 & 0.44 & 0.95 \\
MITDB       & 0.18 & 0.68 & 0.15 & 0.71 \\
GHL         & 0.68 & 0.83 & 0.62 & 0.83 \\
SMD         & 0.40 & 0.87 & 0.33 & 0.81 \\
LTDB        & 0.40 & 0.78 & 0.45 & 0.76 \\
SVDB        & 0.50 & 0.87 & 0.49 & 0.87 \\
PSM         & 0.19 & 0.75 & 0.22 & 0.65 \\
TAO         & 0.10 & 0.54 & 0.73 & 0.83 \\
OPPORTUNITY & 0.12 & 0.30 & 0.12 & 0.30 \\
CreditCard  & 0.02 & 0.71 & 0.06 & 0.68 \\
CATSv2      & 0.24 & 0.68 & 0.16 & 0.64 \\
SMAP        & 0.50 & 0.83 & 0.50 & 0.80 \\
SWaT        & 0.51 & 0.82 & 0.36 & 0.71 \\
GECCO       & 0.31 & 0.74 & 0.05 & 0.58 \\
Exathlon    & 0.95 & 0.96 & 0.92 & 0.95 \\
\midrule
\textbf{Overall}
& \textbf{0.49} & \textbf{0.80} & \textbf{0.51} & \textbf{0.81} \\
\bottomrule
\end{tabular}
\caption{Performance of DTEC on each of the 17 dataset families in TSB-AD-M.}
\label{tab:dataset-results}
\end{table}

\subsection{Additional Implementation Details}
\label{app:impl-details}

\paragraph{Training window sampling.}
Windows are extracted at stride~\(1\).
When the number of training windows exceeds~\(2048\), a random subsample
of~\(2048\) windows is used for predictor training and reference learning.
At test time, all windows are used without subsampling.

\paragraph{Causal CNN predictor.}
The predictor \(f_\theta\) consists of three causal dilated convolutional layers
followed by a pointwise \(1\!\times\!1\) convolution.
Each causal layer uses kernel size~\(5\) with dilations \(1,2,4\), respectively,
and GELU activation; the hidden width is~\(64\).
Causality is enforced by left-padding each layer with
\((k\!-\!1)\!\times\!\text{dilation}\) zeros, giving a total receptive field
of~\(29\) time steps.
The final \(1\!\times\!1\) convolution maps back to \(D\) output channels.
The predictor is optimized with AdamW (weight decay \(10^{-4}\)) and gradient
clipping at norm~\(1.0\).

\paragraph{Multi-scale set \(\mathcal{H}\).}
Let \(\tau\) denote the median decorrelation lag across variables, estimated as
the first lag at which the FFT-based autocorrelation of each variable drops
below \(e^{-1}\), clipped to \([3,1000]\).
The maximum scale is
\(h_{\max}=\min(2\tau+1,\,T_{\mathrm{tr}})\),
and the number of candidate scales is
\(k=\min\!\bigl(9,\,\max(3,\,\lceil\log_2(h_{\max}+1)\rceil)\bigr)\).
The \(k\) scales are logarithmically spaced between~\(3\) and
\(h_{\max}\), rounded to the nearest integer, clipped to
\([3,\,T_{\mathrm{tr}}]\), and deduplicated, yielding the final set
\(\mathcal{H}\).

\paragraph{Moving average \(A_h(q)_t\).}
Each local average \(A_h(q)_t\) is computed as a centered moving
average of width~\(h\) with nearest-value boundary padding.
Because the detector operates offline over the full test sequence, using a
centered window is consistent with the evaluation setting.

\paragraph{Entropic regularization \(\epsilon_{\mathrm{ot}}\).}
The regularization strength is set adaptively per dataset rather than fixed
globally.
After initializing the \(M\) reference supports from training-window patch
medians, we compute the squared distance from every training patch point to its
nearest initial support.
\(\epsilon_{\mathrm{ot}}\) is then set to the median of these nearest-support
costs, clipped to \([0.05,\,5.0]\).
This data-adaptive scheme keeps the entropy scale commensurate with the typical
patch-to-support distance regardless of the dataset.

\paragraph{Sinkhorn iterations.}
The number of Sinkhorn iterations is fixed at \(I_{\mathrm{sk}}=20\) for both
barycenter learning and test-time scoring.

\paragraph{Barycenter optimization.}
The \(M\) reference supports are initialized by the coordinate-wise median of
the \(n\)-th patch points across all training windows for each position
\(n=1,\ldots,M\).
The supports are then optimized with Adam (learning rate \(0.1\)) for
\(T_{\mathrm{bar}}=30\) steps with gradient clipping at norm~\(5.0\) and
mini-batch size \(\min(256,\,\text{batch\_size})\).
The reference weights remain uniform and are not optimized.

\section{Computational Efficiency Results}
\label{app:efficiency}

Table~\ref{tab:efficiency} reports the average training-and-inference runtime per subset and the number of trainable parameters for all compared methods on TSB-AD-M. Runtime is measured on a single NVIDIA RTX 4060 8GB GPU under the common evaluation protocol, excluding the time for computing evaluation metrics.

\begin{table}[ht]
\centering
\small
\setlength{\tabcolsep}{8pt}
\begin{tabular}{@{}lrr@{}}
\toprule
Method & Time (s) & Param (M) \\
\midrule
PCA            &   63 & --   \\
KMeansAD       &   13 & --   \\
CNN            &    9 & 0.01 \\
OmniAnomaly    &  141 & 0.03 \\
USAD           &    6 & 0.01 \\
EIF            &   69 & --   \\
TimesNet       &   87 & 0.07 \\
FITS           &   27 & 0.02 \\
iTransformer   &   33 & 0.3  \\
CATCH          &  658 & 181  \\
DADA           &    5 & 1.8  \\
CrossAD        & 2591 & 0.9  \\
STREAM-VAE     &  258 & 2.7  \\
MMPAD          & 1145 & --   \\
PaAno          &   26 & 0.3  \\
TimeRCD        &   11 & 39   \\
\midrule
\textbf{DTEC (Ours)} & \textbf{10} & \textbf{0.05} \\
\bottomrule
\end{tabular}
\caption{Average training-and-inference runtime per subset and trainable parameter count on TSB-AD-M. Methods without trainable parameters are marked with `--'.}
\label{tab:efficiency}
\end{table}

\end{document}